\documentclass[sigconf,nonacm]{acmart}
\AtBeginDocument{%
  }

\usepackage{csquotes}

\begin{document}

\title{The Augsburger Zechzettel Dataset: Evaluating Handwritten Text Recognition Beyond Error Rates}

\author{Fabio Mariani}
\affiliation{%
  \institution{University of Augsburg}
  \country{Germany}
}

\author{Helmut Graser}
\affiliation{%
  \institution{University of Augsburg}
  \country{Germany}
}

\author{B. Ann Tlusty}
\affiliation{%
  \institution{Bucknell University}
  \state{Pennsylvania}
  \country{USA}
}

\author{Annemarie Friedrich}
\authornote{Corresponding author. Email: \texttt{annemarie.friedrich@uni-a.de}}
\correspondingauthor
\email{annemarie.friedrich@uni-a.de}
\affiliation{%
  \institution{University of Augsburg}
  \country{Germany}
}

\renewcommand{\shortauthors}{Mariani et al.}

\begin{abstract}
\textbf{Purpose.}
Handwritten text recognition (HTR) enables large-scale access to historical manuscripts, but recognition performance can deteriorate when models encounter handwriting styles and linguistic patterns that differ from those seen during training.
Aggregate error rates quantify recognition performance but provide limited insight into how errors vary across such characteristics or whether model confidence reliably reflects these differences.

\textbf{Methods.}
We introduce the Augsburger Zechzettel (\enquote{drinking slips}) Dataset,\footnote{An illustrative sample is available at \url{https://github.com/zechzettel/sample_data}.} comprising 471 manually reviewed sixteenth-century document images and 3,259 aligned text lines.
Constructed through a human-in-the-loop workflow, the dataset combines expert transcriptions with a taxonomy of handwriting styles and linguistic characteristics.
Using our new resource, we test TrOCR, a transformer-based HTR model, fine-tuned on existing transcribed historical German manuscripts, performing an in-depth evaluation of character error rate (CER) and model confidence.

\textbf{Results.}
Our new heterogeneous dataset is highly challenging: corpus-level CER increases from 0.0669 on the in-domain reference test set to 0.2711 on the Zechzettel data.
Line-level confidence shows relatively close aggregate agreement with observed character accuracy, yet CER and confidence vary across characteristics captured in the dataset's metadata.
Lines described as difficult to read exhibit higher error and lower confidence, whereas nonstandard linguistic forms and spans associated with person and location names show lower confidence despite similar or lower observed mean error.

\textbf{Conclusion.}
These findings show that confidence scores extracted from TrOCR do not uniformly reflect recognition difficulty and highlight the importance of considering historically meaningful characteristics such as writing practices and linguistic variation when interpreting HTR confidence scores.
\end{abstract}




\begin{teaserfigure}
\centering
\includegraphics[width=\linewidth]{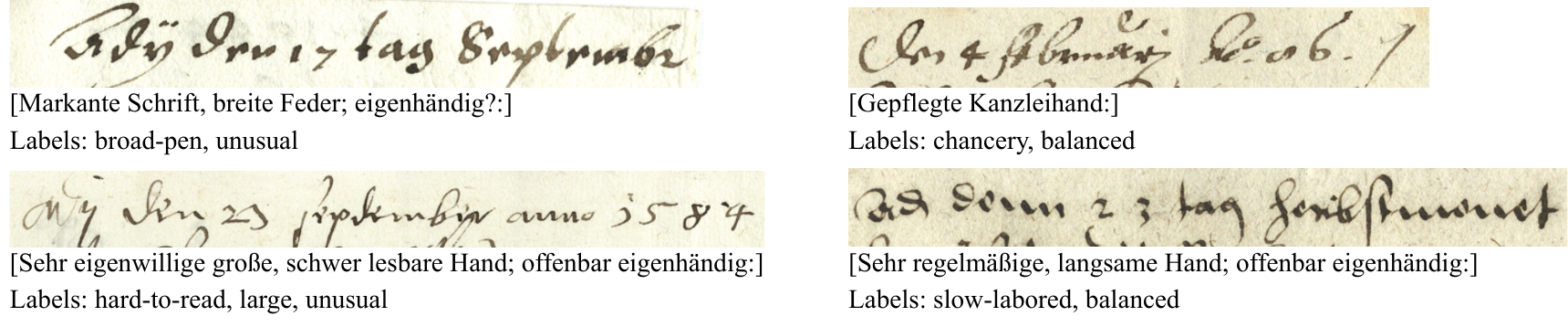}
\caption{Examples of expert handwriting descriptions and their corresponding taxonomy labels. Individual descriptions may produce multiple labels representing different handwriting characteristics. Manuscript images: Stadtarchiv Augsburg, RSA I 811--812, 1584 and 1586.}
\label{fig:handwriting-taxonomy-examples}
\end{teaserfigure}

\maketitle

\section{Introduction}

Handwritten text recognition (HTR) supports large-scale transcription, search, and corpus construction in digital-heritage workflows \citep{Nockels2024,nockels2022understanding}.
However, recognition performance on held-out material from a model's training collections does not necessarily transfer to other archival collections \citep{garridomunoz2025generalization,Hodel2021}.
This limitation is particularly consequential for heterogeneous manuscripts, where handwriting and linguistic variation are themselves part of the historical evidence.
Aggregate error rates provide an overall measure of recognition performance but conceal how errors vary across different characteristics of the source material.
Model confidence may help assess transcription reliability when reference transcriptions are unavailable, but its relationship with recognition accuracy across different handwriting and linguistic characteristics remains unclear.
A more detailed assessment of HTR reliability therefore requires examining recognition error and confidence in relation to the properties of the source material.

\begin{figure}[htbp]
\centering
\includegraphics[width=\linewidth]{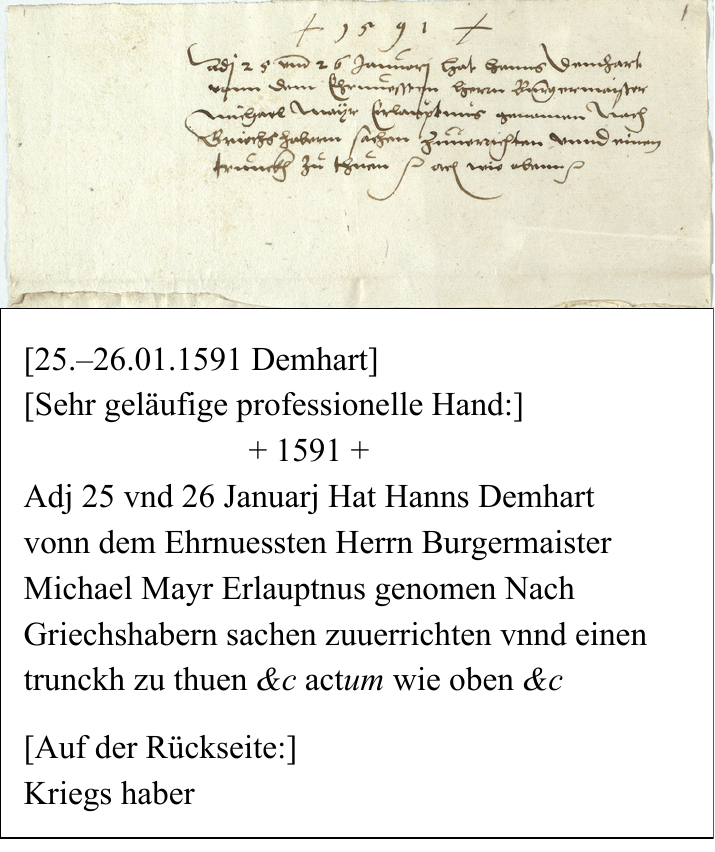}
\caption{Example of a Zechzettel with its expert transcription and qualitative notes. Manuscript image: Stadtarchiv Augsburg, RSA I 814, 1591. Zechzettel concerning Hanns Demhart, dated 25--26 January 1591. The expert notes describe the writing as a very fluent professional hand and also preserve the transcription of the reverse side, \emph{Kriegs haber}.}
\label{fig:zechzettel-example}
\end{figure}

We investigate these challenges using the Augsburger Zechzettel (\enquote{drinking slips}), preserved in the Augsburg City Archives under RSA I 811--816 \citep{graser2011quellen,graser2019hat}. The surviving collection comprises approximately 1,800 handwritten slips dating from 1583 to 1605. Produced in connection with municipal restrictions on drinking outside the city walls, which were closely related to alcohol taxation, the slips documented permissions to consume alcohol in surrounding villages for social and business occasions \citep{tlusty2001bacchus,tlusty2014full}. They typically recorded dates, locations, and participants, ranging from short lists of names to longer accounts. Many were written by occasional rather than trained scribes and exhibit substantial variation in handwriting, layout, spelling, dialect, and written fluency. These characteristics make the collection both historically valuable and particularly relevant for evaluating HTR under heterogeneous handwriting and linguistic conditions. \autoref{fig:zechzettel-example} illustrates a slip alongside its expert transcription and qualitative notes.

As a new HTR benchmark, we introduce the Augsburger Zechzettel Dataset, comprising 471 manually reviewed document images from the years 1584, 1586, and 1591, with 705 text regions and 3,259 aligned text lines.
Because the manuscript images and existing expert transcriptions were not directly linked, constructing the dataset required matching transcriptions to individual documents and text lines \citep{Mariani2026Zechzettel}.
We address this through a human-in-the-loop workflow combining document extraction, layout annotation, transcription alignment, and manual verification.
We also convert expert descriptions of handwriting and language into a multi-label taxonomy, providing interpretable categories for analyzing recognition accuracy and model confidence.

Using this resource, we evaluate a Transformer-based Optical Character Recognition (TrOCR) model \citep{Li2023trocr} fine-tuned on a reference corpus of historical German manuscripts, without further fine-tuning on the Zechzettel.
We additionally include a publicly available Kraken recognizer as an off-the-shelf baseline for comparing recognition accuracy and confidence.
Cross-collection recognition performance is assessed using character error rate (CER), while recognition error and model confidence are examined across handwriting types and linguistic characteristics captured by the metadata taxonomy.
We further manually annotate person, location, and date mentions in a subset of the dataset to analyze recognition reliability for these specific types of information that have high relevance to downstream use in historical studies.

Our experiments reveal a substantial cross-collection performance gap, despite relatively close aggregate agreement between model confidence and observed character accuracy.
Compared with the off-the-shelf Kraken baseline, TrOCR achieves a slightly lower corpus-level CER (0.2711 versus 0.2827) but substantially better confidence-accuracy agreement (ECE of 0.0342 versus 0.2387).
A finer-grained evaluation shows that lower confidence is not always associated with higher recognition error across handwriting and linguistic characteristics or entity mentions.
These findings suggest that model confidence may reflect learned linguistic expectations alongside visual recognition difficulty, highlighting the importance of interpreting confidence in relation to the characteristics of the source material.

Our work contributes a reference corpus and baseline models for layout segmentation and HTR (Section~3), a manually verified Zechzettel dataset constructed through iterative layout adaptation and transcription alignment (Section~4), and a fine-grained evaluation of recognition accuracy and confidence across handwriting and linguistic characteristics and entity mentions (Section~5).

\section{Related Work}

Historical HTR has traditionally relied on line-level pipelines that separate document layout analysis from text recognition, as in Transkribus \citep{colutto2019} and eScriptorium \citep{Kiessling2019}. Neural HTR systems such as Kraken \citep{kiessling2019kraken} and PyLaia \citep{puigcerver2017} commonly use convolutional-recurrent architectures to transcribe segmented text lines. 
In Kraken, which we use as a baseline, convolutional layers extract visual features, recurrent layers model sequential dependencies, and Connectionist Temporal Classification (CTC) decodes frame-level predictions into character sequences without explicit character segmentation.
Transformer-based architectures such as TrOCR \citep{Li2023trocr} instead use encoder-decoder models to generate transcriptions directly from line images. More recent page-level approaches integrate text localization, reading order, and recognition within a single framework \citep{Coquenet2023}. In this paper, we adopt line-level evaluation to relate recognition accuracy and model confidence to expert-derived handwriting and linguistic characteristics assigned at the text-region level.

The transfer of HTR models across historical manuscript collections remains challenging, particularly when writing styles and linguistic conventions differ between training and evaluation material. The READ competitions established benchmarks for recognition and adaptation with limited target-domain ground truth \citep{Sanchez2016,Strauss2018}. Later studies investigated general models across historical hands and collections \citep{Hodel2021}, as well as mixed models and document-specific fine-tuning \citep{Reul2022}. Such evaluations depend on reliable reference transcriptions aligned with manuscript images. Existing scholarly editions can provide these data, as demonstrated by the Bullinger Digital workflow \citep{Stroebel2024}, although transcription and alignment errors can compromise ground-truth quality \citep{Jungo2023}. However, aligned transcriptions alone do not explicitly capture the handwriting and linguistic variation that complicates cross-collection transfer. The Zechzettel dataset addresses this limitation by combining manually verified line-level transcriptions with structured, expert-derived annotations of these characteristics.

With reference transcriptions, recognition performance is commonly assessed using character error rate (CER) and word error rate (WER). Where ground truth is unavailable, alternative quality estimation methods include lexical statistics and language-model-based measures \citep{strobel2022evaluation}, learned error predictors \citep{clerice2022groundtruth}, and probabilistic approaches \citep{vidal2026wer}. Model confidence offers another estimate of reliability from the recognizer's own probabilities, but its agreement with observed accuracy requires examination \citep{ayllon2024calibration}. This also raises questions about how confidence behaves across different handwriting and linguistic characteristics. Document image quality assessment (DIQA) offers a complementary perspective by examining visual factors such as contrast, noise, and image degradation \citep{alaei2023diqa,li2018cgdiqa}.

Recognition quality also matters for extracting information from historical documents. Previous work examined how transcription errors affect downstream information extraction and named-entity recognition \citep{prasad2018benchmarking,hamdi2023indepth}. Other studies integrated handwriting recognition and named-entity extraction through sequential or joint architectures \citep{carbonell2018joint,boros2020charters}. More recently, entity-aware evaluation has examined the transcription accuracy and recoverability of named entities in historical documents \citep{marino2026entityaware}.

Our study brings these perspectives together by examining recognition error and model confidence in relation to expert-described handwriting and linguistic variation, as well as manually annotated person, location, and date mentions.

\section{Reference Corpus and Baseline Models}
\label{sec:reference-models}

The experimental workflow separates layout segmentation, which identifies text regions and lines in manuscript images, from HTR, which transcribes the extracted line images.
For both tasks, we train baseline models on a reference corpus of publicly available historical German manuscripts.
Both models subsequently support the construction of the Zechzettel dataset: the segmentation model provides initial layout annotations, while the HTR model generates provisional transcriptions used to support the manual alignment of expert transcriptions with document images and text lines. The HTR model is then evaluated on the Zechzettel without further fine-tuning on the collection.

\noindent\textbf{Reference corpus.}
The reference corpus comprises 1,117 pages from five German manuscript collections spanning the 17th to 19th centuries: \textit{Ratsprotokolle}  \citep{Sanchez2016}, \textit{Reiseberichte}, \textit{Dresdner Hofdiarium}, \textit{Konzilsprotokolle} \citep{Muehlberger2019b}, and \textit{Senatsprotokolle} \citep{Huff2022}.\footnote{Source datasets: \textit{Ratsprotokolle}, \url{https://doi.org/10.5281/zenodo.1164045}; \textit{Dresdner Hofdiarium}, \url{https://doi.org/10.5281/zenodo.15303398}, \url{https://doi.org/10.5281/zenodo.15303243}, \url{https://doi.org/10.5281/zenodo.14356190}; \textit{Konzilsprotokolle}, \url{https://doi.org/10.5281/zenodo.215383}; \textit{Senatsprotokolle}, \url{https://github.com/ubtue/Ground-Truth/tree/main/Senatsprotokolle}; \textit{Reiseberichte}, \url{https://hainhofer.hab.de/reiseberichte/muenchen1603} and \url{https://hainhofer.hab.de/reiseberichte/stuttgart1621}.} 
Four collections originate from publicly available ground-truth datasets. The fifth, \textit{Reiseberichte}, comprises early-seventeenth-century travel accounts by the Augsburg merchant Philipp Hainhofer, providing material geographically and chronologically close to the Zechzettel. We constructed the dataset by aligning edited transcriptions from a digital edition \citep{Wenzel2019} with manuscript images.
All collections are partitioned at page level into approximately 80\% training, 10\% validation, and 10\% test data, yielding 893, 112, and 112 pages, respectively.
The layout annotations comprise 2,924 text regions and 30,335 text lines, while excluding 53 lines without transcription content yields 30,282 HTR image-transcription pairs (24,140 training, 2,952 validation, and 3,190 test samples).

\noindent\textbf{Layout segmentation.}
Layout segmentation is formulated as a two-class oriented object detection task, predicting bounding boxes for text regions and text lines.
Ultralytics YOLOv11 models \citep{redmon2016yolo} are fine-tuned on the reference corpus, with polygonal annotations converted to minimum-area oriented rectangles where necessary.\footnote{Model documentation and checkpoints: \url{https://docs.ultralytics.com/models/yolo11/}.}
Five model variants (nano, small, medium, large, and extra-large) are compared across three random seeds, training for up to 300 epochs with early stopping (patience 100) and selecting checkpoints by mean average precision (mAP), averaged over overlap thresholds from 0.50 to 0.95.
Mean validation performance ranges from $0.835\pm0.003$ for the nano (YOLOv11-N) variant to $0.860\pm0.004$ for both the large (YOLOv11-L) and extra-large (YOLOv11-X) variants.
Given their identical mean performance, YOLOv11-L is selected for its lower computational cost.
The selected run achieves $\mathrm{mAP@0.5:0.95}=0.863$ on validation and $0.821$ on the held-out test set ($0.838$ for regions and $0.803$ for lines).

\noindent\textbf{Handwritten text recognition.}
For line-level HTR, we further fine-tune the large handwritten TrOCR model\footnote{Pretrained checkpoint: \url{https://huggingface.co/microsoft/trocr-large-handwritten}.} on the 24,140 training lines of the reference corpus.
We evaluate eight configurations combining learning rates of $1\times10^{-5}$ and $5\times10^{-5}$, warmup ratios of $0$ and $0.1$, and weight decay values of $0$ and $0.01$, with three random seeds per configuration, up to 20 epochs, and early stopping with a patience of 5.
Models are selected using validation CER, computed as $(S+D+I)/N$ from character substitutions, deletions, and insertions relative to the reference length.
The best configuration (learning rate $5\times10^{-5}$, no warmup, weight decay $0.01$), using greedy decoding, yields a mean validation CER of $0.0422\pm0.0008$ across seeds; its best run achieves $0.0414$ on validation.
The selected model achieves a CER of $0.0669$ on the held-out test set.

\textbf{Off-the-shelf HTR model baseline.}
As an external baseline, we use a publicly available Kraken recognizer~\citep{kiessling2019kraken} trained on historical German manuscripts, including \textit{Ratsprotokolle}, \textit{Konzilsprotokolle}, and \textit{Senatsprotokolle}, which are also included in our reference corpus.\footnote{Pretrained checkpoint: \url{https://zenodo.org/records/7933463}.}

\section{Augsburger Zechzettel Dataset}

We construct the Augsburger Zechzettel Dataset by combining historical document images, expert transcriptions, and qualitative handwriting descriptions.
This section describes our human-in-the-loop approach that constructs a high-quality HTR benchmark dataset from data originating in a previous historical study \citep{graser2011quellen}.

\subsection{Source Material}
Because source scans each include several photographs, we first extract individual slips and then iteratively annotate their layout, aligning expert transcriptions with text lines, and converting qualitative expert-sourced handwriting descriptions into structured metadata.
The source material consists of 252 compound photographs, covering the available years between 1583 and 1596 as well as 1605, from which 1,897 document images were extracted. Some slips were photographed on both sides.
The accompanying textual resources comprise 15 Microsoft Word files containing 1,841 expert transcriptions and qualitative notes.
Although both resources are organized by year, they lack explicit correspondence between individual transcriptions, document images, and text lines.

For the present study, we focus on 471 manually reviewed document images from 1584, 1586, and 1591, representing a selected subset of the larger collection for which both manuscript images and expert transcriptions are available.

\subsection{Document Extraction and Layout Annotation}
Individual slips are extracted from compound photographs using foreground segmentation and watershed-based separation.
Different photographic backgrounds are handled through color-based or grayscale thresholding, while overlapping slips and paper folds sometimes require manual correction of the automatically detected document boundaries.

The extracted documents are subsequently annotated with text regions and lines using an iterative human-in-the-loop workflow initialized with the YOLOv11-L model trained on the reference corpus described in \autoref{sec:reference-models}.
To assess the model's transfer to the Zechzettel, 51 documents from 1591 are manually annotated from scratch and reserved as an independent test set.
The baseline achieves a line $\mathrm{mAP@0.5}$ of $0.926$, but its line $\mathrm{mAP@0.5:0.95}$ decreases to $0.616$, indicating that localization accuracy remains a limitation at stricter overlap thresholds. 
The first adaptation stage uses baseline predictions for 120 documents from 1586, which are manually reviewed and corrected to fine-tune the first in-domain model (v1).
This model is then used to pre-annotate 300 documents from 1584.
After manual correction, the annotations from both years are combined to train a second model (v2).
Both stages use the baseline training settings, with up to 300 epochs, early stopping (patience 100), and 10\% of the respective training-year annotations reserved for validation.
The 1591 subset remains excluded from training and validation throughout both stages.

The resulting dataset contains 471 manually reviewed document images, 705 text regions, and 3,259 text lines, distributed across the three years as shown in Table~\ref{tab:zechzettel-layout-annotations-by-year}.

\begin{table}[t]
\centering
\begin{tabular}{llccc}
\toprule
Year & Layout split & Documents & Regions & Lines \\
\midrule
1584 & Training & 300 & 407 & 1,977 \\
1586 & Training & 120 & 226 & 936 \\
1591 & Test & 51 & 72 & 346 \\
\midrule
Total & & 471 & 705 & 3,259 \\
\bottomrule
\end{tabular}
\caption{Distribution of manually reviewed document images, text regions, and text lines in the Augsburger Zechzettel Dataset. The training and test designations refer to layout segmentation.}
\label{tab:zechzettel-layout-annotations-by-year}
\end{table}

\begin{figure*}[t]
\centering
\includegraphics[width=0.9\textwidth]{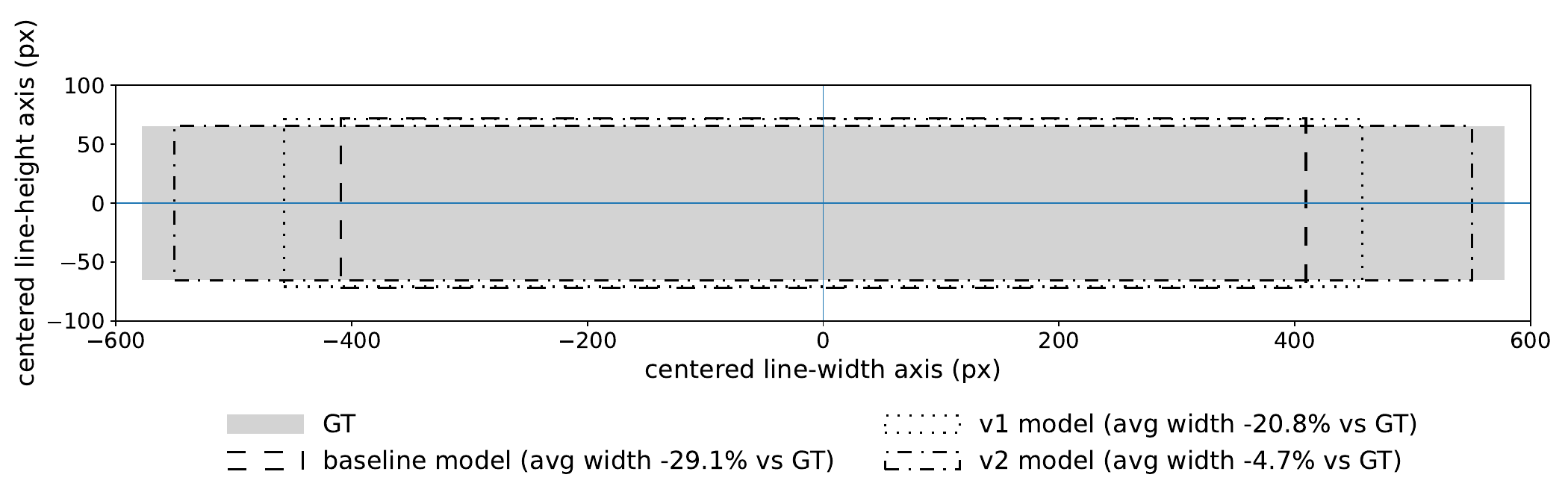}
\caption{Centered and orientation-normalized average line boxes on the held-out 1591 test set. The gray filled box represents ground truth, while the outlines show predictions from the baseline, v1, and v2 models. Improvements primarily concern horizontal line extent.}
\label{fig:zechzettel-line-boxes}
\end{figure*}

On the held-out 1591 test set, overall $\mathrm{mAP@0.5:0.95}$ increases from $0.538$ for the baseline to $0.674$ for v1 and $0.785$ for v2.
For text lines, the corresponding scores increase from $0.616$ to $0.719$ and $0.846$.
A comparison of mean line-box widths further shows that the relative difference from ground truth decreases from $29.1\%$ for the baseline to $20.8\%$ for v1 and $4.7\%$ for v2 (\autoref{fig:zechzettel-line-boxes}).

The iterative approach also reduces the required manual annotation effort.
Manual annotation of 51 test documents required approximately eight hours (9 minutes per document). Correcting baseline predictions for 120 documents required ten hours (5 minutes per document), while correcting v1 predictions for 300 documents required fourteen hours (3 minutes per document).
Although these measurements are not from a controlled timing experiment, they suggest that improved pre-annotations can make dataset construction more efficient.

\subsection{Expert Transcription Alignment}

The expert transcriptions are stored separately from the manuscript images, without explicit references to image filenames, and must therefore be matched to individual document crops and text lines.
The Word files are parsed into transcription units and converted into a semi-diplomatic representation that retains editorial information, including abbreviation markup, deletions, and superscripts.
Non-lexical signs are regularized, while qualitative expert notes are separated from the transcription text and preserved as annotation metadata.

Alignment proceeds at document and line level.
First, the baseline HTR model produces provisional transcriptions for the extracted line images.
While the layout segmentation model is iteratively adapted to the Zechzettel data during dataset construction, the HTR model remains unchanged to support subsequent cross-collection evaluation.
Character-level normalized Levenshtein similarity is then used to match expert transcription units to document crops within the same year, enforcing one-to-one assignments.
Within each matched document, expert transcription lines are assigned to the image lines using the same similarity measure.
The provisional HTR text is subsequently replaced by the expert transcription, and the resulting annotations are manually reviewed.

\begin{figure}[t]
\centering
\includegraphics[width=\linewidth]{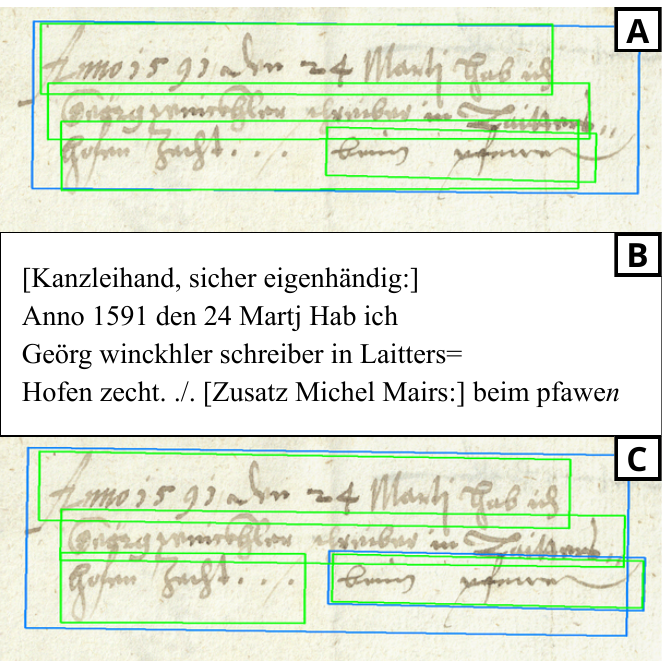}
\caption{Example of interpretive refinement during manual review. In the automatic layout segmentation (A), the prediction for the third line contains two overlapping text-line annotations: one covering the entire line and another isolating the phrase \emph{beim pfawen}. In the expert transcription (B), the phrase is recorded as part of the same line, although an expert note identifies it as an addition written by another hand. In the final reviewed annotation (C), this distinction is represented in the layout by separating the added phrase from the main text and annotating it as a distinct text line within its own text region. Manuscript image: Stadtarchiv Augsburg, RSA I 814, 1591. Zechzettel by Geörg Winckhler, dated 24 March 1591, with an addition by Michel Mairs, Bürgermeister.}
\label{fig:alignment}
\end{figure}

Discrepancies between automatic and manually reviewed alignments can arise from residual layout errors and differences between the structure of the expert transcriptions and the visual arrangement of the manuscript. As illustrated in \autoref{fig:alignment}, manual review can resolve these discrepancies while preserving distinctions not captured by automatic alignment.

To assess the potential for extending the dataset with reduced manual layout annotation, we evaluate the alignment procedure on the documents from 1591 using v2 layout predictions. All 51 transcription units are correctly matched to their document crops.
At line level, 313 of the 350 automatically generated pairs match the 346 manually verified line-transcription pairs, considering both spatial correspondence and identical text. This corresponds to 90.46\% recall and 89.43\% precision.

\subsection{Handwriting Taxonomy}

The expert transcriptions include qualitative notes describing handwriting characteristics, writing practices, and linguistic variation.
Examples are shown in \autoref{fig:handwriting-taxonomy-examples}.
To support the analysis of recognition error and model confidence, we convert the descriptions into a structured multi-label taxonomy.
Rather than identifying individual scribes or establishing a formal paleographic classification, the taxonomy operationalizes expert observations as interpretable attributes of the manuscript material.

The taxonomy comprises 28 labels organized into six categories.
The full set is shown in \autoref{tab:qualifier-mean-performance}.
\textit{Script Type} captures references to writing traditions and styles, including notarial and chancery hands, ornate writing, and calligraphic forms.
\textit{Execution} describes perceived writing fluency, regularity, skill, and legibility, distinguishing characteristics such as \texttt{fluent}, \texttt{balanced}, \texttt{untrained}, \texttt{slow-labored}, and \texttt{hard-to-read}.
\textit{Size} distinguishes large and small writing, while \textit{Trace} concerns the visual appearance of the written mark, including low contrast and the use of broad or thin pen nibs.
\textit{Form} captures distinctive letter shapes and line characteristics, such as unusual or angular forms, irregular line orientation, and elongated strokes.
Finally, \textit{Language} identifies dialectal or otherwise nonstandard linguistic forms, allowing linguistic variation to be examined separately from visual handwriting characteristics.

The categories are not mutually exclusive, reflecting the fact that expert notes often combine several observations.
\autoref{fig:handwriting-taxonomy-examples} illustrates this correspondence between the original manuscript, the expert description, and the resulting labels.
These examples illustrate how a single expert assessment can describe multiple dimensions of handwriting rather than a single handwriting class.

The taxonomy is implemented through rule-based matching of expressions in the expert notes.
Spelling and typographical variants are normalized before classification, while selected negated expressions are handled explicitly to preserve their intended meaning; for example, \enquote{nicht ungeübt} (not unpracticed) is mapped to \texttt{skilled}.
Labels are assigned to the text regions associated with the original expert notes and propagated to the lines contained within those regions.
Consequently, line-level evaluations use handwriting characteristics inherited from expert descriptions rather than independently assessed for each line.

\section{Cross-Collection HTR Evaluation}

We evaluate the fine-tuned TrOCR model and the off-the-shelf Kraken baseline on the manually reviewed Zechzettel dataset, without further fine-tuning on this collection.

\subsection{Evaluation Setup}
Recognition accuracy is measured using CER at three aggregation levels.
Corpus-level CER aggregates character edits across all reference characters, whereas line-level CER is computed separately for each line. Mean line-level CER is then reported both overall and for individual handwriting qualifier groups.
For the entity-mention analysis, recognition error is computed over aligned reference-prediction spans. These measures are not directly interchangeable.

Before evaluation, graphically equivalent signs, including dash-like and cross-like marks, are normalized, and editorial markup is removed while retaining its textual content.
Text enclosed in \texttt{<em>}, including abbreviation expansions and \texttt{\&c} (short for \emph{et cetera}), is treated as optional: for example, \texttt{Herr<em>en</em>} is evaluated against both \texttt{Herren} and \texttt{Herr}, retaining the lower CER.
When multiple expansions occur, all combinations are considered.
Two lines consisting entirely of optional text are excluded because omitting this text would leave an empty reference, resulting in 3,257 evaluation lines.

For TrOCR, model confidence is derived from the probabilities assigned by the autoregressive decoder to generated tokens.
For a line image \(X\) and its generated token sequence \(Y=(y_1,\ldots,y_T)\), confidence is defined as the geometric mean of the token probabilities:
\[
\operatorname{Conf}(Y)=
\exp\left(
\frac{1}{T}
\sum_{t=1}^{T}
\log p(y_t\mid y_{1:t-1},X)
\right).
\]
Special tokens are excluded from this calculation.
The geometric mean reduces dependence on sequence length while remaining sensitive to low-probability tokens \citep{virk2024}.

For Kraken, we likewise compute line-level confidence as the geometric mean of character-level recognition scores, excluding leading and trailing whitespace. Unlike TrOCR's subword-token probabilities, these scores are defined at the character level.

\subsection{Cross-Collection Performance and Calibration}

The TrOCR model achieves a corpus-level CER of 0.0669 on the held-out reference-corpus test set, compared with 0.2711 on the Zechzettel, corresponding to a more than fourfold increase in recognition error. The off-the-shelf Kraken baseline achieves a comparable corpus-level CER of 0.2827 on the Zechzettel.
The cross-collection performance gap may reflect differences between the reference corpus, comprising administrative records, court diaries, and travel accounts, and the Zechzettel, characterized by heterogeneous handwriting, spelling, and scribal experience.

\begin{figure}[htbp]
\centering
\includegraphics[width=0.8\linewidth]{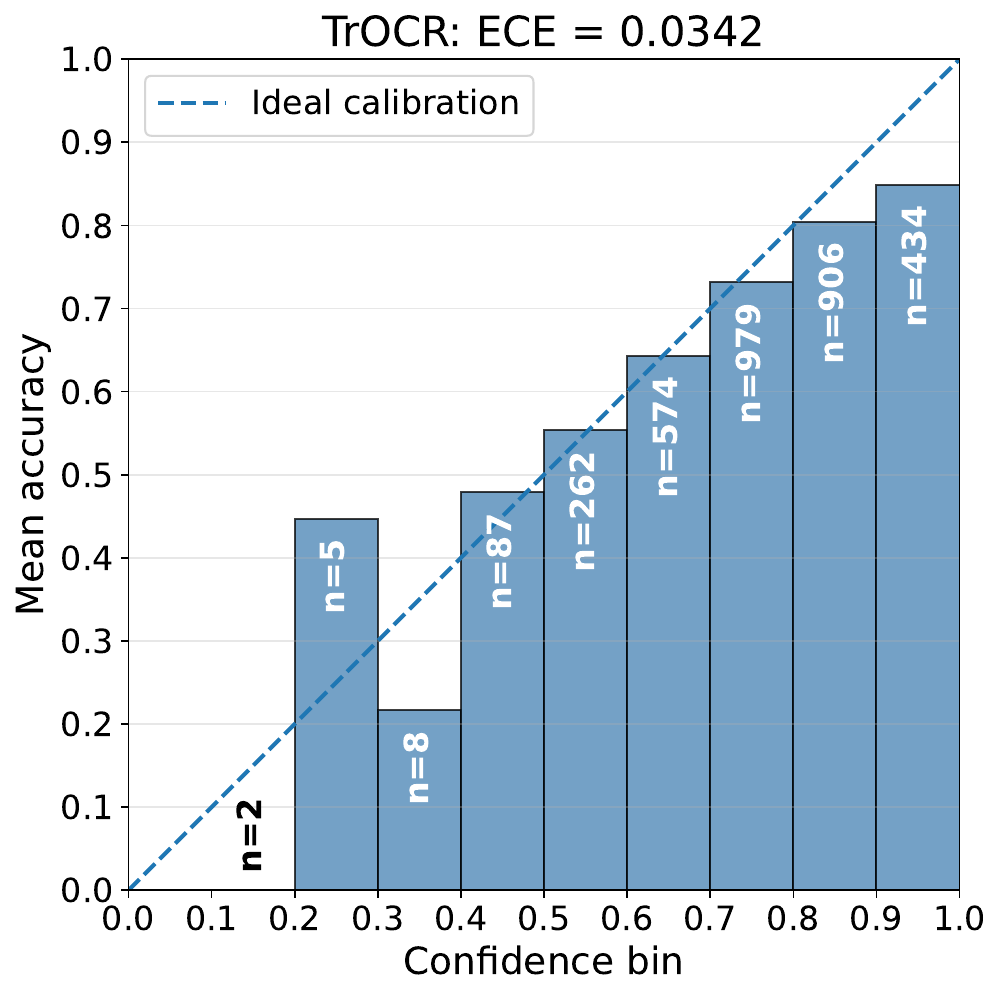}

\vspace{4pt}

\includegraphics[width=0.8\linewidth]{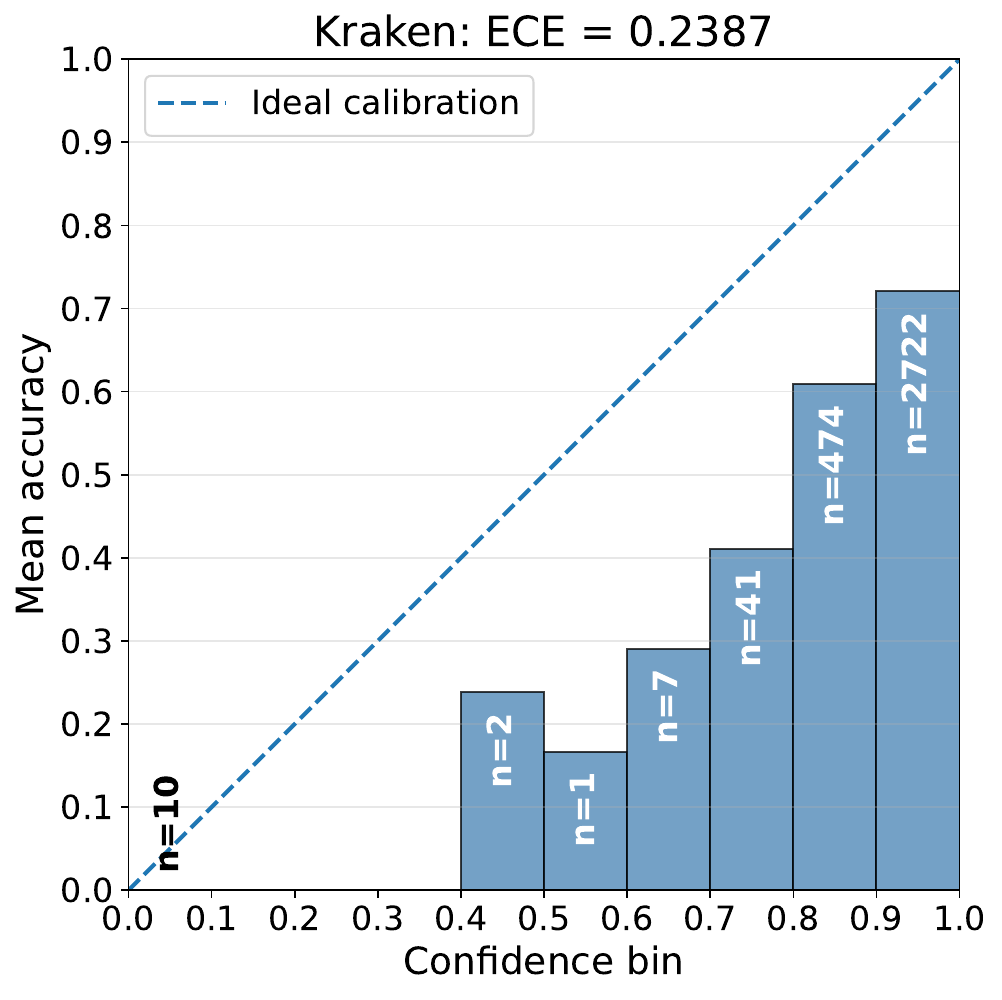}
\caption{Line-level confidence calibration on the Zechzettel for TrOCR (top) and Kraken (bottom). Bars show mean observed character accuracy within each confidence bin, annotations indicate the number of lines ($n$), and the dashed line represents perfect calibration.}
\label{fig:htr-line-calibration}
\end{figure}

To examine confidence-accuracy agreement on the Zechzettel, we compare line-level confidence with observed character accuracy, defined as $\max(0,1-\mathrm{CER})$.
We quantify their aggregate agreement using Expected Calibration Error (ECE) \citep{Guo2017}, computed with ten equal-width confidence bins by weighting the absolute difference between mean confidence and mean observed accuracy by the proportion of lines in each bin.
Figure~\ref{fig:htr-line-calibration} shows the calibration results for both models.
TrOCR achieves an ECE of 0.0342, indicating relatively close aggregate agreement between confidence and observed accuracy per bin.
Some overconfidence remains among the highest-confidence predictions, where observed accuracy falls below the diagonal, i.e., the ideal calibration. 
Kraken, in contrast, exhibits substantially higher mean line-level confidence (0.9357 versus 0.7612 for TrOCR) and a much higher ECE (0.2387 versus 0.0342). Thus, despite relatively similar recognition error, the two models show markedly different confidence-accuracy agreement under the adopted measure.

\subsection{Recognition Reliability across Handwriting Qualifiers}

\begin{table*}[t]
\centering
\small
\begin{tabular}{llrrrrrr}
\hline
Category & Qualifier & Lines & Docs & Mean CER & $\Delta$CER & Mean Conf & $\Delta$Conf \\
\hline
\texttt{Overall} &  & 3257 & 471 & 0.2729 & +0.0000 & 0.7612 & +0.0000 \\
\hline
\texttt{Script Type} & \texttt{latin} & 15 & 2 & 0.2344 & -0.0385 & 0.7392 & -0.0220 \\
\texttt{} & \texttt{chancery} & 300 & 73 & 0.2490 & -0.0239 & 0.7857 & +0.0245 \\
\texttt{} & \texttt{calligraphic} & 175 & 33 & 0.2785 & +0.0056 & 0.7684 & +0.0072 \\
\texttt{} & \texttt{ornate} & 269 & 29 & 0.2800 & +0.0071 & 0.7414 & -0.0198 \\
\texttt{} & \texttt{notarial} & 791 & 117 & 0.2806 & +0.0077 & 0.7589 & -0.0023 \\
\hline
\texttt{Execution} & \texttt{slow-labored} & 296 & 41 & 0.2305 & -0.0424 & 0.7776 & +0.0164 \\
\texttt{} & \texttt{imbalanced} & 658 & 94 & 0.2508 & -0.0221 & 0.7658 & +0.0046 \\
\texttt{} & \texttt{professional} & 449 & 74 & 0.2585 & -0.0144 & 0.7783 & +0.0171 \\
\texttt{} & \texttt{fluent} & 535 & 77 & 0.2630 & -0.0099 & 0.7611 & -0.0001 \\
\texttt{} & \texttt{skilled} & 238 & 37 & 0.2671 & -0.0058 & 0.7573 & -0.0039 \\
\texttt{} & \texttt{fast-labored} & 77 & 12 & 0.2683 & -0.0046 & 0.7510 & -0.0102 \\
\texttt{} & \texttt{balanced} & 131 & 19 & 0.2723 & -0.0006 & 0.7666 & +0.0054 \\
\texttt{} & \texttt{untrained} & 128 & 15 & 0.2752 & +0.0023 & 0.7708 & +0.0096 \\
\texttt{} & \texttt{blotchy} & 273 & 42 & 0.2758 & +0.0029 & 0.7517 & -0.0095 \\
\texttt{} & \texttt{scrawly} & 110 & 20 & 0.2852 & +0.0123 & 0.7353 & -0.0259 \\
\texttt{} & \texttt{hard-to-read} & 19 & 3 & 0.4212 & +0.1483 & 0.7289 & -0.0323 \\
\hline
\texttt{Size} & \texttt{large} & 475 & 68 & 0.2540 & -0.0189 & 0.7654 & +0.0042 \\
\texttt{} & \texttt{small} & 256 & 46 & 0.2928 & +0.0199 & 0.7450 & -0.0162 \\
\hline
\texttt{Trace} & \texttt{broad-pen} & 149 & 21 & 0.2271 & -0.0458 & 0.8039 & +0.0427 \\
\texttt{} & \texttt{thin-pen} & 142 & 18 & 0.2612 & -0.0117 & 0.7657 & +0.0045 \\
\texttt{} & \texttt{low-contrast} & 371 & 65 & 0.2726 & -0.0003 & 0.7657 & +0.0045 \\
\hline
\texttt{Form} & \texttt{long-strokes} & 18 & 3 & 0.1622 & -0.1107 & 0.8384 & +0.0772 \\
\texttt{} & \texttt{round} & 17 & 2 & 0.1944 & -0.0785 & 0.7995 & +0.0383 \\
\texttt{} & \texttt{irregular-lines} & 147 & 21 & 0.2459 & -0.0270 & 0.7761 & +0.0149 \\
\texttt{} & \texttt{unusual} & 342 & 50 & 0.2737 & +0.0008 & 0.7524 & -0.0088 \\
\texttt{} & \texttt{angular} & 95 & 10 & 0.2749 & +0.0020 & 0.7545 & -0.0067 \\
\texttt{} & \texttt{slanted} & 44 & 7 & 0.3158 & +0.0429 & 0.7267 & -0.0345 \\
\hline
\texttt{Language} & \texttt{nonstandard-language} & 92 & 13 & 0.2519 & -0.0210 & 0.7437 & -0.0175 \\
\hline
\end{tabular}
\caption{Mean line-level CER and confidence for lines annotated with each handwriting qualifier. Qualifiers are ordered by ascending mean CER within each category. $\Delta$CER and $\Delta$Conf report the difference between the qualifier-specific mean and the overall mean across all 3,257 lines. Because the taxonomy is multi-label, lines may contribute to more than one qualifier group.}
\label{tab:qualifier-mean-performance}
\end{table*}

To examine how recognition reliability varies with expert-described handwriting and linguistic characteristics, \autoref{tab:qualifier-mean-performance} compares mean line-level CER and confidence across taxonomy qualifiers, reporting their differences from the overall means ($\Delta$CER and $\Delta$Conf).
Because the taxonomy is multi-label, qualifier groups may overlap. These comparisons are exploratory and do not isolate the effects of individual characteristics, particularly when qualifiers co-occur or are represented by few lines.

Several qualifiers associated with visual difficulty exhibit above-average recognition error and below-average confidence. The clearest example is \texttt{hard-to-read}, with a $\Delta$CER of +0.1483 and a $\Delta$Conf of -0.0323, although this qualifier covers only 19 lines from three documents. Kraken similarly exhibits elevated CER for \texttt{hard-to-read} ($\Delta$CER=+0.1354), but a smaller decrease in confidence ($\Delta$Conf=-0.0052).

For TrOCR, the same general pattern is observed for \texttt{slanted}, \texttt{small}, and \texttt{scrawly}, whereas \texttt{broad-pen} writing shows lower error and higher confidence. Other handwriting characteristics show less intuitive relationships with recognition accuracy. For example, \texttt{slow-labored} and \texttt{imbalanced} writing exhibit below-average CER, despite descriptions that might suggest irregular or less practiced execution. Likewise, \texttt{low-contrast} writing performs close to the overall mean.

For \texttt{nonstandard-language} (92 lines from 13 documents), CER is below average ($\Delta$CER=-0.0210), but confidence is also lower ($\Delta$Conf=-0.0175).
This divergence is consistent with the possibility that dialectal spelling and uncommon linguistic forms receive lower probabilities from TrOCR's autoregressive decoder even when they are transcribed relatively accurately.

For comparison, Kraken also exhibits below-average CER for \texttt{nonstandard-language} ($\Delta$CER=-0.0246), but unlike TrOCR, its mean confidence is slightly above its overall average ($\Delta$Conf=+0.0093).

\subsection{Recognition Reliability across Entity Mentions}

Beyond handwriting characteristics, recognition reliability may vary across named entity mentions, which are typically highly relevant to historical research.
We examine this variation using manually annotated person (\texttt{PERSON}), location (\texttt{LOCATION}), and date (\texttt{DATE}) mentions in the 1591 Zechzettel subset.

Reference and predicted word sequences are aligned using edit-distance-based dynamic programming over spans of up to five words, accommodating differences in word segmentation. Recognition error is calculated over the aligned spans, while span confidence is computed as the geometric mean of the corresponding word confidences, each derived from generated subword-token probabilities. Spans crossing entity and non-entity boundaries are assigned to a separate \texttt{MIXED} category. Deletion-only spans contribute to recognition error but are excluded from mean confidence because no predicted word confidence is available.

\begin{table}[htbp]
\centering
\begin{tabular}{lrrr}
\toprule
Span category & Spans & Mean CER & Mean Conf. \\
\midrule
All & 1,709 & 0.2842 & 0.8032 \\
Non-entity & 1,098 & 0.2765 & 0.8296 \\
\texttt{DATE} & 154 & 0.3383 & 0.7533 \\
\texttt{LOCATION} & 65 & 0.2544 & 0.7885 \\
\texttt{PERSON} & 377 & 0.2819 & 0.7540 \\
\texttt{MIXED} & 15 & 0.4744 & 0.7258 \\
\bottomrule
\end{tabular}
\caption{Recognition error and confidence across aligned spans in the 1591 subset. Mean span-level CER excludes insertion-only spans but includes deletions. Confidence is averaged over spans with available prediction scores.}
\label{tab:entity-span-performance}
\end{table}

As shown in Table~\ref{tab:entity-span-performance}, \texttt{DATE} spans exhibit higher mean CER and lower confidence than non-entity spans. The elevated mean CER of spans containing digits (0.3576) suggests that numerical forms may contribute to the recognition difficulty of dates. In contrast, \texttt{PERSON} and \texttt{LOCATION} spans receive lower confidence despite comparable or slightly lower recognition error than non-entity spans.

The lower confidence observed for \texttt{PERSON} and \texttt{LOCATION} spans resembles the pattern observed for \texttt{nonstandard-language}. One possible explanation is that locally specific names contain uncommon character sequences that receive lower probabilities from TrOCR's autoregressive decoder.

\section{Discussion and Outlook}

Our findings show that confidence and CER provide complementary rather than interchangeable perspectives on HTR reliability.
Although confidence exhibits relatively close aggregate agreement with observed accuracy, lower mean confidence is not always associated with higher recognition error across handwriting characteristics and entity mentions.
The Kraken baseline further shows that similar recognition accuracy can be accompanied by substantially different confidence-accuracy agreement.
However, differences in training data and confidence estimation prevent attributing this contrast to model architecture alone.
From the perspective of tool criticism, confidence scores may influence which documents are prioritized for manual review or included in downstream analyses, potentially giving uncertain computational outputs an appearance of reliability \citep{vanes2018tool,dobson2021interpretable}.

The expert-derived annotations help contextualize these differences.
Handwriting described as difficult to read is associated with higher error and lower confidence, whereas nonstandard linguistic forms and person and location names can receive lower confidence without a corresponding increase in CER.
Dates, by contrast, exhibit both higher error and lower confidence.
These patterns are consistent with the possibility that confidence reflects not only visual recognition difficulty but also the linguistic expectations of TrOCR's autoregressive decoder. The contrasting pattern observed for Kraken is consistent with this possibility, although differences in training data and confidence estimation limit its interpretation.

Such distinctions are particularly relevant for historical research, where handwriting, spelling, dialect, and writing practices constitute evidence rather than merely sources of recognition noise~\citep{Grund2023}.
Confidence-based quality assessment should therefore account for historically meaningful variation instead of treating low-confidence predictions uniformly as transcription errors.

Several limitations remain.
The detailed analyses of handwriting qualifiers and entity mentions focus on TrOCR and a single target collection, while Kraken serves only as an external baseline.
The handwriting qualifiers are overlapping, region-derived annotations with uneven sample sizes, and the entity-mention analysis is restricted to the annotated 1591 subset.
The results are therefore descriptive and do not isolate the effects of individual characteristics or establish whether the observed patterns generalize to other models and manuscript collections.

Future work will extend the Augsburger Zechzettel Dataset and evaluate these relationships across larger and more diverse historical collections.
The taxonomy could also support transcription-difficulty prediction and more targeted human review by identifying visual and linguistic characteristics associated with different patterns of recognition error and uncertainty.
The iterative annotation and alignment workflow provides a basis for expanding the dataset and adapting this approach to other collections with existing images, expert transcriptions, and qualitative descriptions.

\section{Conclusion}

This study introduced the Augsburger Zechzettel Dataset, comprising 471 historical document images, 3,259 annotated text lines, and an expert-derived taxonomy of handwriting and linguistic characteristics.
Combining manually reviewed transcriptions with these annotations enabled a fine-grained evaluation of HTR reliability on heterogeneous historical material.

A TrOCR model trained on other historical German manuscript collections showed a substantial cross-collection performance gap, with corpus-level CER increasing from 0.0669 on the reference test set to 0.2711 on the Zechzettel.
The external Kraken baseline achieved comparable recognition accuracy on the Zechzettel (CER=0.2827), but showed substantially weaker aggregate confidence-accuracy agreement under the adopted ECE-based measure.
Although TrOCR model confidence showed relatively close aggregate agreement with observed character accuracy, its relationship with recognition error varied across handwriting and linguistic characteristics.
Visually difficult handwriting generally showed higher error and lower confidence, whereas nonstandard linguistic forms and person and location names could receive lower confidence without corresponding increases in error.

By examining recognition errors and confidence in relation to interpretable characteristics of the source material, the proposed approach provides a more nuanced assessment of transcription reliability than aggregate error rates alone.

\section*{Acknowledgements}

We sincerely thank Klaus Vogelgsang for an amazing city tour of Augsburg during which he pointed us to this very interesting dataset and put us in touch with the experts Helmut Graser and B. Ann Tlusty.
We thank Regina Dauser for valuable discussions on the historical background and methodology.
The authors gratefully acknowledge the scientific support and HPC resources provided by the Erlangen National High Performance Computing Center (NHR@FAU) of the Friedrich-Alexander-Universität Erlangen-Nürnberg (FAU) under the BayernKI project v110ee.
BayernKI funding is provided by Bavarian state authorities.



\bibliographystyle{ACM-Reference-Format}
\bibliography{references}

\clearpage
\appendix

\section{Handwriting examples}

\begin{figure}[h]
  \centering
  \includegraphics[width=\textwidth,height=0.9\textheight,keepaspectratio]{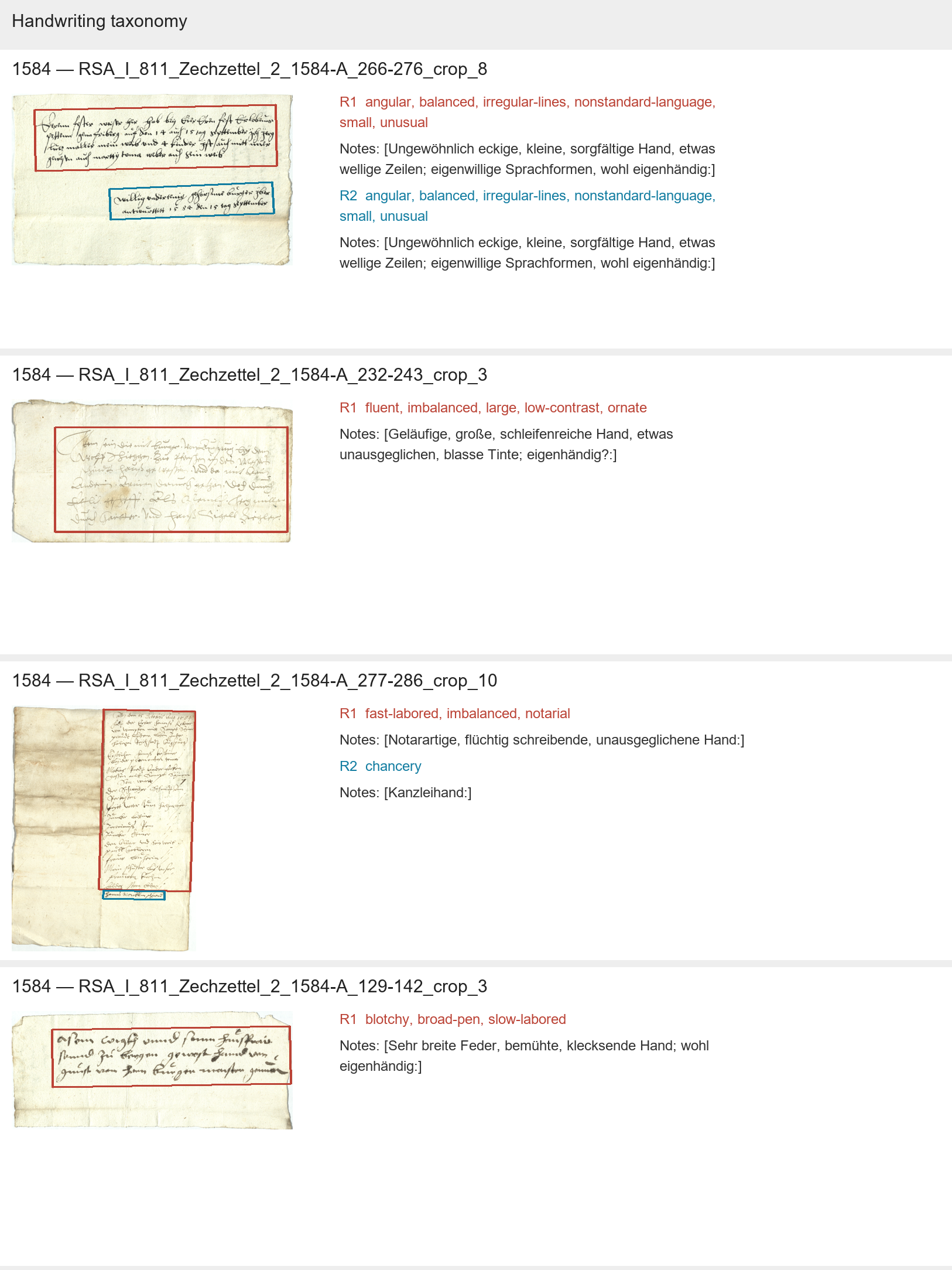}
  \caption{Handwriting overview (1).}
  \label{fig:app-handwriting-overview-1}
\end{figure}
\clearpage

\begin{figure}[p]
  \centering
  \includegraphics[width=\textwidth,height=0.9\textheight,keepaspectratio]{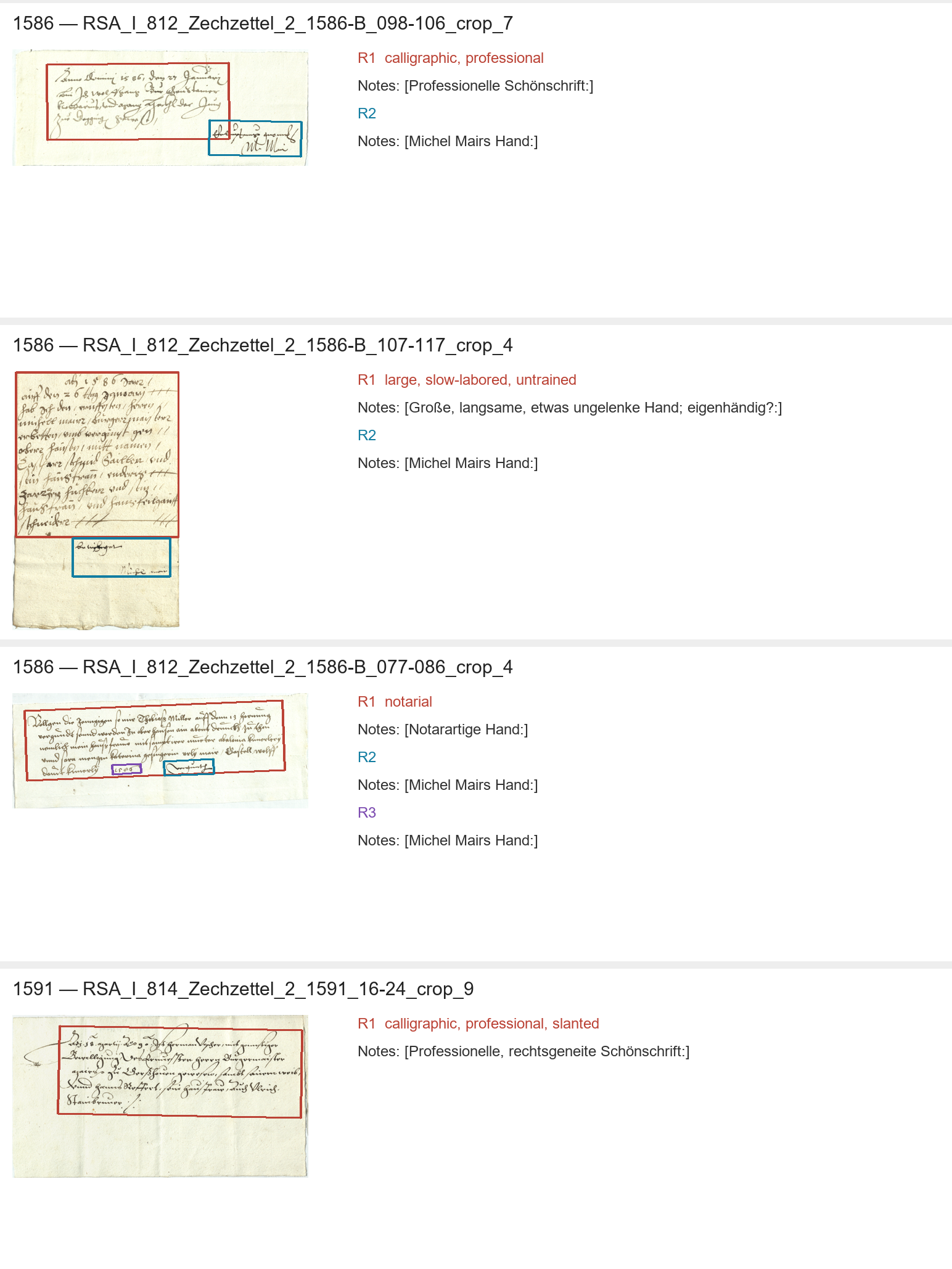}
  \caption{Handwriting overview (2).}
  \label{fig:app-handwriting-overview-2}
\end{figure}
\clearpage

\begin{figure}[p]
  \centering
  \includegraphics[width=\textwidth,height=0.9\textheight,keepaspectratio]{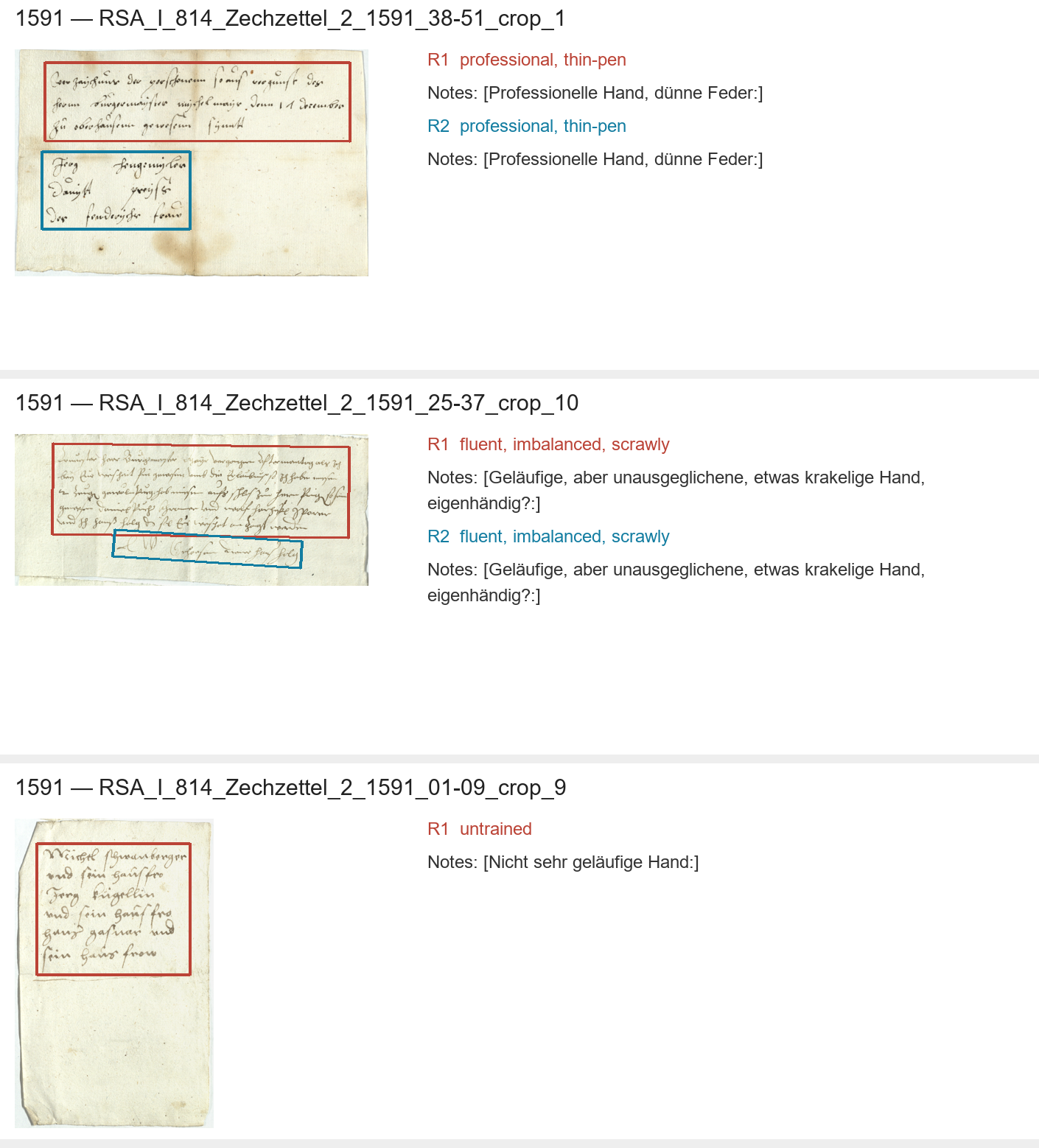}
  \caption{Handwriting overview (3).}
  \label{fig:app-handwriting-overview-3}
\end{figure}
\clearpage

\section{Named entities}

\begin{figure}[h]
  \centering
  \includegraphics[width=\textwidth,height=0.9\textheight,keepaspectratio]{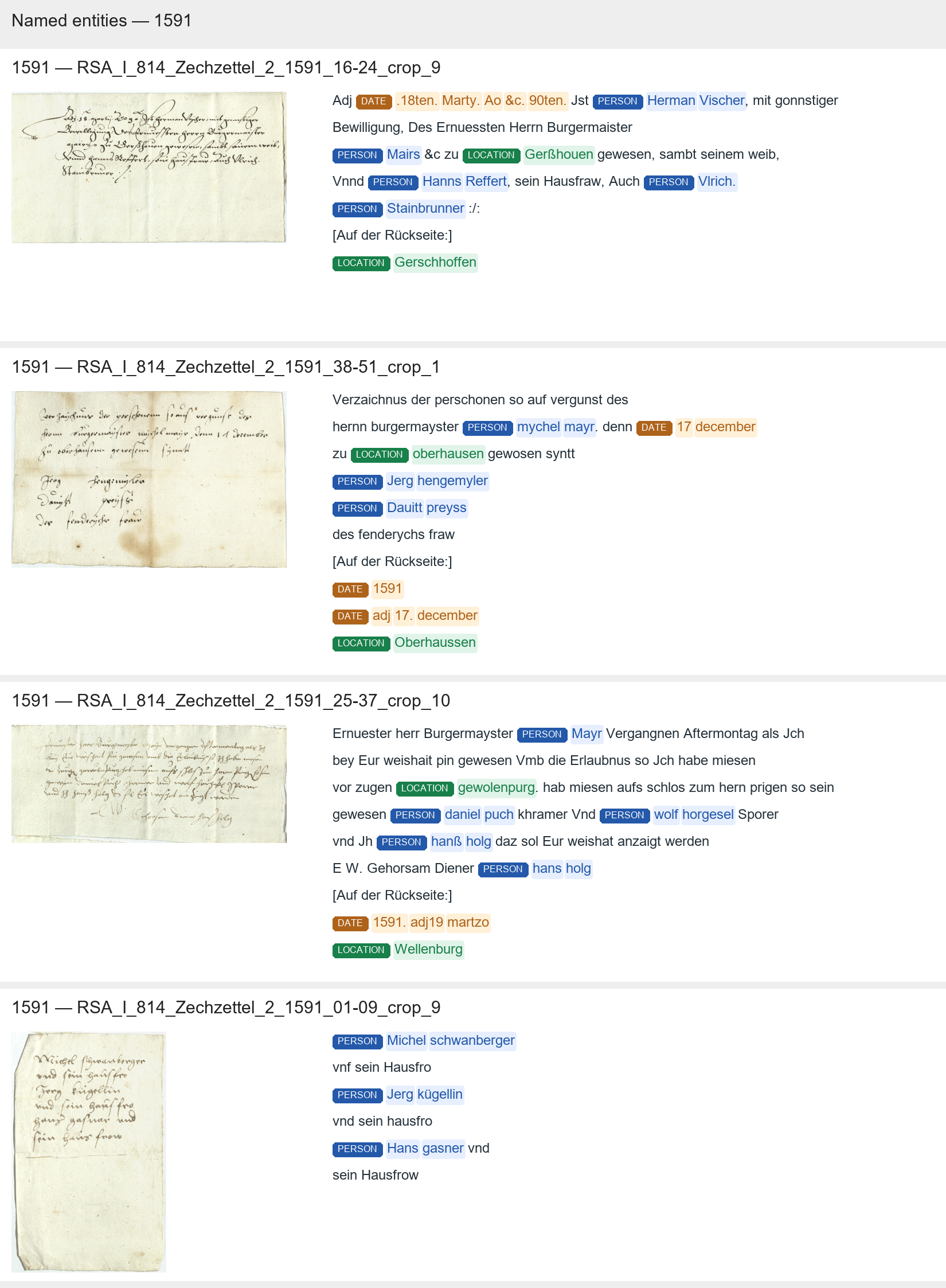}
  \caption{Named entities overview.}
  \label{fig:app-named-entities-overview}
\end{figure}
\clearpage

\end{document}